\documentclass[conference]{IEEEtran}
\IEEEoverridecommandlockouts
\usepackage{cite}
\usepackage{amsmath,amssymb,amsfonts}
\usepackage{algorithmic}
\usepackage{graphicx}
\usepackage{textcomp}
\usepackage{xcolor}
\usepackage{makecell}
\usepackage{booktabs}
\usepackage[textsize=tiny]{todonotes}
\def\BibTeX{{\rm B\kern-.05em{\sc i\kern-.025em b}\kern-.08em
    T\kern-.1667em\lower.7ex\hbox{E}\kern-.125emX}}

    \makeatletter
\newcommand{\linebreakand}{%
  \end{@IEEEauthorhalign}
  \hfill\mbox{}\par
  \mbox{}\hfill\begin{@IEEEauthorhalign}
}
\makeatother

\begin{document}

\title{Spikemaxxing: more expression per spike at
    less hardware cost using learned reordering matrices
}
\author{
\IEEEauthorblockN{Sebastian Fieldhouse}
\IEEEauthorblockA{\textit{College of Semiconductor Research} \\
\textit{National Tsing Hua University}}
\and
\IEEEauthorblockN{Yi-Chiao Wang}
\IEEEauthorblockA{\textit{Department of Electrical Engineering} \\
\textit{National Tsing Hua University}}
\and
\IEEEauthorblockN{Chi-Wei Kao}
\IEEEauthorblockA{\textit{Department of Electrical Engineering} \\
\textit{National Tsing Hua University}}
\and
\IEEEauthorblockN{Erfan Bayat}
\IEEEauthorblockA{\textit{Independent Researcher}}
\and
\IEEEauthorblockN{Jericho Fajardo}
\IEEEauthorblockA{\textit{International Semiconductor and IC Design Program} \\
\textit{National Tsing Hua University}}
\and
\IEEEauthorblockN{Nathaniel Rensly}
\IEEEauthorblockA{\textit{Department of Electrical Engineering} \\
\textit{National Tsing Hua University}}
\linebreakand
\IEEEauthorblockN{Kea-Tiong Tang}
\IEEEauthorblockA{\textit{Department of Electrical Engineering} \\
\textit{National Tsing Hua University}}
}
\maketitle

\begin{abstract}
Motivated by the issue of power consumption of AI algorithms in digital hardware, we propose a novel low power neural network layer, which we call LacyNet, an anagram of ``latency", that processes one-hot input and output vectors using time based encoding. LacyNet is built from lower-triangular rectangular injection matrices, and we design it to have a parallelized form that enables parallel training on GPUs as well as a causal recurrent format that can be used to run inference online in a similar manner to spiking neural networks (SNNs). We then show that because our LacyNet can learn to flexibly control output spiking time, it outperforms a single leaky-integrate and fire (LIF) layer in a host of empirical computational expressivity tasks. Additionally, we show that LacyNet's accuracy can scale with depth, and we achieve 67.31\% accuracy on the Spiking Heidelberg Digits dataset encoded using time-to-first spike, 11\% more than an LIF baseline. Finally, we implement LacyNet and an LIF baseline in both synchronous and asynchronous digital circuits to provide strong evidence that it has a power consumption advantage due to decreased transistor switching.
\end{abstract}


\section{Introduction}
SNNs have long been purported as a lower power alternative to traditional ANNs. In theory, one potential benefit SNNs could have is the ability to encode information in time, which would allow them to express more information per operation than ANNs, or to achieve a higher sparsity for the same accuracy. 
One approach to achieve the highest possible sparsity in an SNN would be to utilise time-to-first-spike (TTFS) encoding, where inputs to the model are one-hot vectors.
However, we observe that traditionally used SNN neuron models such as IF and LIF are not able to fully take advantage of the output time steps they are given to express information when operated in a TTFS scheme \cite{eshraghian2023training}.
An example of this would be that IF neurons with no bias term are unable to output spikes on timesteps where they have not received input spikes as it would be impossible for them to surpass their threshold without input "current".
Some works have specifically targeted decreasing the spiking rate in the neural network as a whole via TTFS, however these works often require radically more complicated neuron models, making them innefficient to implement in hardware, rendering their low spike rate moot \cite{stanojevic2024high}. 

As such, in this paper, we make the following contributions:
\begin{itemize}[noitemsep]
    \item we present a novel neural network architecture based on learnable LUTs and reordering matrices than can learn to map multiple input channels of one-hot vectors to multiple output channels of one-hot vectors
    \item we show mechanistically that this network has better processing capabilities on \textit{certain} tasks when compared with LIF and IF layers with empirical experiments
    \item we demonstrate that with appropriate custom digital hardware these networks can achieve energy per inference and switching activity than LIF networks
\end{itemize}

\begin{figure*}[t]
\centering
\includegraphics[width=0.85\textwidth]{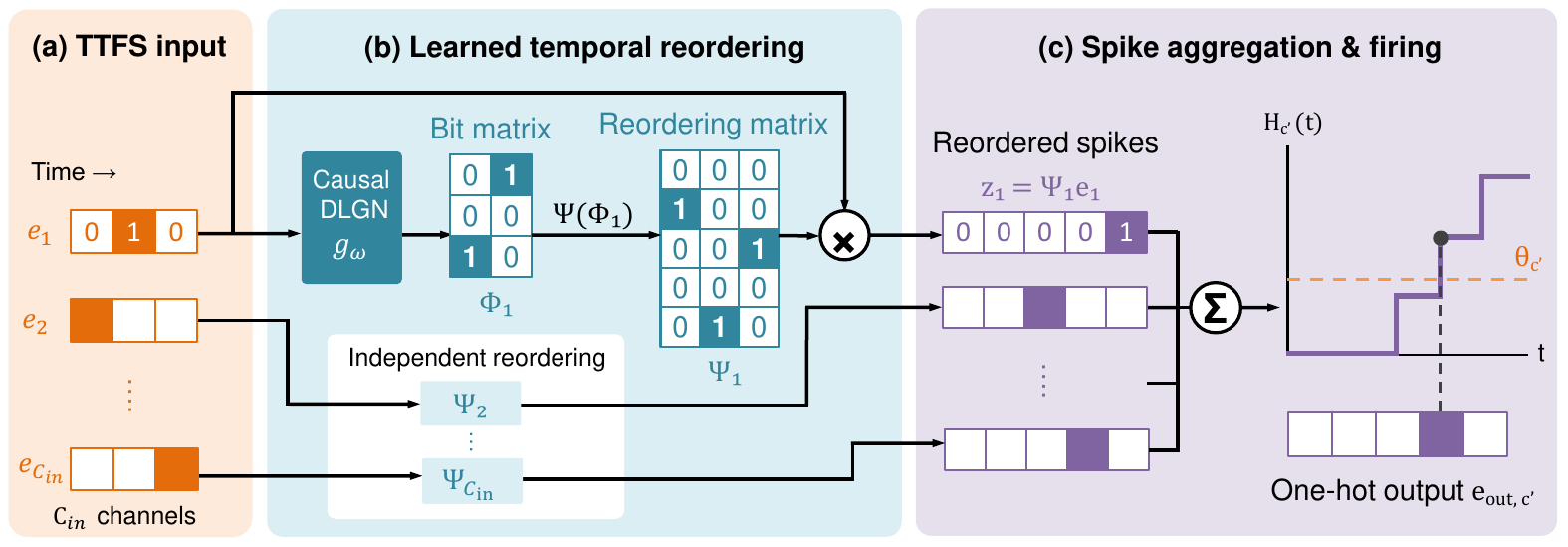}
\caption{Visualisation of LacyNet Algorithm}
\label{fig}
\end{figure*}




\section{Algorithm Setup}
For the design of LacyNet we propose the following requirements: A) Our network architecture must have a continuous representation that allows it to be optimized using gradient descent. 
B) Our architecture must have an online inference mode that is strictly causal.
C) Our architecture must be able to map multiple channels of one-hot encoded vectors to one-hot output vectors, and be able to mix information between these channels


As such, we define our problem as mapping a set of input channels $\mathbf{C}_{\text{in}}$ to a set of output channels $\mathbf{C}_{\text{out}}$, where each input channel is a one-hot vector $\mathbf{e}_{\text{in}}$. Thus,
\[
\mathbf{C}_{\text{in}} = \begin{bmatrix} \mathbf{e}_{\text{in}, 1} \\ \vdots \\ \mathbf{e}_{\text{in}, C} \end{bmatrix} \in \bigl(\{0, 1\}^T\bigr)^C, \quad \mathbf{e}_{\text{in}, c} \in \{0, 1\}^T, \quad \|\mathbf{e}_{\text{in}, c}\|_1 = 1
\]
where $C$ is our number of channels and $T$ is the length of the one-hot vector and can also be regarded as a discrete timestep.
Our goal is to create an operator which can map these input channels to the output channels, which could be expressed as

\[
f_\mu : \bigl(\{0, 1\}^T\bigr)^{C_{\text{in}}} \longrightarrow \bigl(\{0, 1\}^T\bigr)^{C_{\text{out}}}
\]

We consider that a permutation matrix can be used to map a one-hot vector $\mathbf{e_{in,a}}$ to an output one-hot vector $\mathbf{e_{out,b}}$. Works such as NeuralSort \cite{grover2019stochastic} show that such permutation matrices can be learned using gradient descent, however if we use a square permutation matrix we may violate our causality requirement, for if the square permutation matrix learns to move any position in the input vector forward in time, this implies it will learn to move another position backwards in time. We give the example below to illustrate our point:

\[
\begin{bmatrix}
1 & 0 & 0 & 0 & 0 \\
0 & 0 & 0 & 1 & 0 \\
0 & 0 & 1 & 0 & 0 \\
0 & 1 & 0 & 0 & 0 \\
0 & 0 & 0 & 0 & 1
\end{bmatrix}
\begin{bmatrix}
a \\ b \\ c \\ d \\ e
\end{bmatrix}
=
\begin{bmatrix}
a \\ d \\ c \\ b \\ e
\end{bmatrix}
\]

for b to move forward in time d has to move backward in time. As such the only square permutation matrix that doesn't violate causality is the identity matrix $I$.
As such, we propose to use lower-triangular rectangular injection matrices. The lower-triangular constraint ensures that pulses can only move forward in time, enforcing causality. The rectangular constraint, i.e. more rows than columns, means that the number of possible time steps that can be expressed by the output of the layer must be more than the input.
Thus we define our reordering matrix as follows: lLet the input have length $m$ and the output length $n$, with $n \ge m$. A lower-triangular rectangular injection matrix is a binary matrix $\boldsymbol{\Psi} \in \{0,1\}^{n \times m}$ that sends a one-hot input $\mathbf{e}_a \in \{0,1\}^{m}$ to a one-hot output $\mathbf{e_b} \in \{0,1\}^{n}$,
\begin{equation*}
    \mathbf{e}_b = \boldsymbol{\Psi} \, \mathbf{e}_a ,
\end{equation*}
and satisfies three conditions:
\begin{align*}
    &\text{(i) lower triangular:} && \mathbf{\Psi_{rj}} = 0 \quad \text{for } r < j, \\
    &\text{\begin{tabular}[t]{@{}l@{}}(ii) every input goes\\ \phantom{(ii) }somewhere:\end{tabular}} && \sum_{r=1}^{n} \mathbf{\Psi_{rj}} = 1 \quad \text{for each } j, \\
    &\text{\begin{tabular}[t]{@{}l@{}}(iii) no two inputs\\ \phantom{(iii) }collide:\end{tabular}} && \sum_{j=1}^{m} \mathbf{\Psi_{rj}} \le 1 \quad \text{for each } r.
\end{align*}
Here $r$ indexes output rows ($1$ to $n$) and $j$ indexes inputs ($1$ to $m$). Input $j$ can only land in rows $j$ to $n$, and there are $(n - m + 1)^m$ such matrices. Where an example of a valid reordering matrix would be: 

\begin{equation*}
    \boldsymbol{\Psi} =
\begin{bmatrix}
    0 & 0 & 0 \\
    1 & 0 & 0 \\
    0 & 0 & 1 \\
    0 & 0 & 0 \\
    0 & 1 & 0
\end{bmatrix}
\end{equation*}

We seek to make this reordering matrix parameterized, such that a neural network can learn to choose a reordering matrix based on the order of input spikes during run time. We note that our reordering matrix can be decomposed into a series of switches applied to a base matrix as below:

\begin{equation*}
\boldsymbol{\Psi} = \left( \prod_{j=m}^{1} \prod_{i=d}^{1} \mathbf{G}_{d+j-i}(c_{j,i}) \right) \mathbf{B}, \qquad d = n - m
\end{equation*}

where our base matrix, $\mathbf{B}$ is defined as 

\begin{equation*}
    \mathbf{B} = \begin{bmatrix} \mathbf{0}_{d \times m} \\ \mathbf{I}_m \end{bmatrix} \in \{0,1\}^{n \times m},
\end{equation*}
and each gate matrix is defined as
\begin{equation*}
    \mathbf{G}_k(c) = \mathbf{I}_n + (1 - c)\,(\mathbf{P}_k - \mathbf{I}_n), \qquad c \in \{0,1\},
\end{equation*}

where $\mathbf{P}_k$ is the $n \times n$ permutation matrix that swaps rows $k$ and $k+1$. $\mathbf{G}_k(c)$ leaves rows k and k + 1 unchanged when c = 1 and swaps them when c = 0.
Every choice of the $c_{j,i}$ gives a valid $\boldsymbol{\Psi}$; requiring $c_{j,1} \le c_{j,2} \le \dots \le c_{j,d}$ for each $j$ makes the choice unique.

We give an example of a $5 \times 2$ case. Here there are six gates:
\begin{gather*}
    \boldsymbol{\Psi} =
    \underbrace{\mathbf{G}_2(c_6)\,\mathbf{G}_3(c_5)\,\mathbf{G}_4(c_4)}_{\text{input } 2}\;
    \underbrace{\mathbf{G}_1(c_3)\,\mathbf{G}_2(c_2)\,\mathbf{G}_3(c_1)}_{\text{input } 1}\;
    \mathbf{B}, \\[4pt]
\mathbf{B} = \begin{bmatrix} 0 & 0 \\ 0 & 0 \\ 0 & 0 \\ 1 & 0 \\ 0 & 1 \end{bmatrix}
\end{gather*}

Multiplying out, with $\bar{c}_i = 1 - c_i$,
\begin{equation*}
    \boldsymbol{\Psi} =
    \begin{bmatrix}
        \bar{c}_1\,\bar{c}_2\,\bar{c}_3 & 0 \\[4pt]
        \bar{c}_1\,\bar{c}_2\,c_3\,c_6 + \alpha\,\bar{c}_6 & \bar{c}_4\,\bar{c}_5\,\bar{c}_6 \\[4pt]
        \bar{c}_1\,\bar{c}_2\,c_3\,\bar{c}_6 + \alpha\,c_6 & \bar{c}_4\,\bar{c}_5\,c_6 \\[4pt]
        \bar{c}_1\,c_2\,\bar{c}_5 + c_1\,c_4\,c_5 & \bar{c}_4\,c_5 \\[4pt]
        c_1\,\bar{c}_4 & c_4
    \end{bmatrix},
\end{equation*}
where
\begin{equation*}
    \alpha = \bar{c}_1\,c_2\,c_5 + c_1\,c_4\,\bar{c}_5 .
\end{equation*}
\begin{equation*}
\mathbf{G}_2(c_6) =
\begin{bmatrix}
    1 & 0 & 0 & 0 & 0 \\
    0 & c_6 & 1 - c_6 & 0 & 0 \\
    0 & 1 - c_6 & c_6 & 0 & 0 \\
    0 & 0 & 0 & 1 & 0 \\
    0 & 0 & 0 & 0 & 1
\end{bmatrix}
\end{equation*}
However, we find that an $n \times m$ reordering matrix has $(n - m + 1)^{m}$ valid combinations, but the number of $c$ values that are used in the above format is $m(n-m)$ which results in $2^{m(n-m)}$ combinations, so in cases when $2^{d} > d + 1$ many $c$ settings produce the same $\mathbf{\Psi}$.
As such, we define a matrix of bits $\boldsymbol{\Phi} \in \{0,1\}^{u \times v}$ that has one row per input timestep $t$, i.e. one row per column of $\mathbf{\Psi}$, and contains exactly the number of bits of data required to fully describe $\mathbf{\Psi}$. We define $u$ and $v$ as
\begin{equation*}
    u = m, \qquad v = \left\lceil \log_2 (n - m + 1) \right\rceil 
\end{equation*}
and we can thus decompose $\Psi$ in terms of $\Phi$ as below
\begin{gather*}
    \boldsymbol{\Psi}(\boldsymbol{\Phi}) = \left( \prod_{j=m}^{1} \prod_{i=d}^{1} \mathbf{G}_{d+j-i}\big(c_{j,i}(\boldsymbol{\Phi})\big) \right) \mathbf{B} \\[4pt]
    c_{j,i}(\boldsymbol{\Phi}) = \sum_{s=0}^{i-1} \prod_{\ell=1}^{v} \Big( \beta_\ell(s)\,\phi_{j,\ell} + \big(1 - \beta_\ell(s)\big)\big(1 - \phi_{j,\ell}\big) \Big)
\end{gather*}
where $\beta_\ell(s) = \lfloor s / 2^{v-\ell} \rfloor \bmod 2$ is the $\ell$-th binary digit of $s$, most significant first.
We note that considering each swap is defined as a binary number rather than a continuous real number this is an expression that lends itself to digital circuit implementation very naturally. For the sake of comprehensibility, we provide an example; in the $5 \times 2$ case ($d = 3$, $v = 2$), take
\begin{equation*}
    \boldsymbol{\Phi} = \begin{bmatrix} 0 & 1 \\ 1 & 1 \end{bmatrix}.
\end{equation*}
Row $\boldsymbol{\phi}_1 = (0, 1)$ is the binary number $1$, so input timestep $1$ makes one swap, and $\boldsymbol{\phi}_2 = (1, 1)$ is the binary number $3$, so input timestep $2$ makes three swaps. The gate values are therefore
\begin{equation*}
    (c_{1,1}, c_{1,2}, c_{1,3}) = (0, 1, 1), \quad
    (c_{2,1}, c_{2,2}, c_{2,3}) = (0, 0, 0),
\end{equation*}
and
\begin{align*}
    \boldsymbol{\Psi}
    &= \mathbf{G}_2(0)\,\mathbf{G}_3(0)\,\mathbf{G}_4(0)\;
       \mathbf{G}_1(1)\,\mathbf{G}_2(1)\,\mathbf{G}_3(0)\;\mathbf{B} \\
    &= \begin{bmatrix} 0 & 0 \\ 0 & 1 \\ 0 & 0 \\ 1 & 0 \\ 0 & 0 \end{bmatrix}
\end{align*}
Input timestep $1$ moves from row $4$ to row $3$, and is then pushed back to row $4$ as input timestep $2$ moves from row $5$ up to row $2$.
Next, we use a DLGN, a type of hardware efficient network form purely of logic gates\cite{petersen2022deep}\cite{fieldhouse2026silicon}, to let the neural network choose an appropriate reordering network based on the spike times in the input channel. That is to say, we want a function that can produce $\mathbf{\Phi}$ from $\mathbf{e_{in}}$. 
This mapping also must preserve causality. We notice that each output timestep $j$ relies on row $j$ of the reordering matrix and thus positions $T \leq j$ from $e_{in}$. As such we declare network $g_{\omega}(x)$ as a series of $T$ DLGNs where each DLGN has inputs of $\{\mathbf{e}_{\text{in}, k}\}_{k < t}$ and outputs a row $j$ of $\mathbf{\Phi}$, and the corresponding rows of $\mathbf{\Phi}$ can then be used to get the next row of $\mathbf{\Psi}$.
Finally, we need to be able to map from multiple input channels to multiple output channels. To do so, we use a separate reordering matrix for every pair of input and output channels. For input channel $c \in \{1, \dots, C_{\text{in}}\}$ and output channel $c' \in \{1, \dots, C_{\text{out}}\}$, the reordering matrix $\boldsymbol{\Psi}^{(c',c)}$, built from its own bit matrix $\boldsymbol{\Phi}^{(c',c)}$, reorders the spike of input channel $c$ for output channel $c'$,
\begin{equation*}
    \mathbf{z}^{(c',c)} = \boldsymbol{\Psi}^{(c',c)}\,\mathbf{e}_{\text{in},c} \in \{0,1\}^{n}.
\end{equation*}
Each $\mathbf{z}^{(c',c)}$ is itself a one-hot vector, so this stage produces $C_{\text{in}} \times C_{\text{out}}$ spikes, one for every pair of channels.

To combine these into a single spike per output channel, each output channel keeps a hidden state $H_{c'}(t)$ that counts the spikes it has received up to timestep $t$,
\begin{equation*}
    H_{c'}(t) = H_{c'}(t-1) + \sum_{c=1}^{C_{\text{in}}} z^{(c',c)}_t, \qquad H_{c'}(0) = 0,
\end{equation*}
and spikes once, at the first timestep where this count reaches a learned threshold $\theta_{c'}$:
\begin{equation*}
    \left(\mathbf{e}_{\mathrm{out},c'}\right)_t =
    \begin{cases}
      1 & \text{if } H_{c'}(t-1) \le \theta_{c'} < H_{c'}(t), \\
      0 & \text{otherwise.}
    \end{cases}
\end{equation*}
 Because $H_{c'}(t)$ never decreases and reaches $H_{c'}(n) = C_{\mathrm{in}}$ at the final
timestep, any threshold $0 \le \theta_{c'} < C_{\mathrm{in}}$ produces exactly one output spike,
    so $\mathbf{e}_{\mathrm{out},c'}$ is again one-hot. Output channel $c'$ therefore fires when the
    $(\lfloor \theta_{c'} \rfloor + 1)$-th of its incoming spikes arrives: with $\theta_{c'} = 0.5$ it
    fires on the first arrival, and with $\theta_{c'} = C_{\mathrm{in}} - 0.5$ on the last. The hidden
    state is where information from different input channels is combined, and since $H_{c'}(t)$
    depends only on spikes up to timestep $t$, this stage is also causal.

\subsection{Relaxation}
    For training, we relax every discrete step so the layer is differentiable. As in DLGNs, each gate
    outputs the softmax-weighted mixture of the 16 two-input Boolean functions, so the bits
    $\phi_{j,\ell}$ lie in $[0,1]$ and the expression for $c_{j,i}(\boldsymbol{\Phi})$ becomes the
    probability that the lift of input timestep $j$ is less than $i$, making $\boldsymbol{\Psi}$ a
    weighted mixture of valid reordering matrices whose columns each sum to 1. The step threshold is
    replaced by a sigmoid, $(\mathbf{e}_{\mathrm{out},c'})_t = \sigma\big(H_{c'}(t) - \theta_{c'}\big)
    - \sigma\big(H_{c'}(t-1) - \theta_{c'}\big)$, which gives a distribution over the output spike
    time; at inference we take the argmax gate, which gives 0/1 bits for which the same expressions
    return the hard $\boldsymbol{\Psi}$ exactly, and use the step threshold.

\section{Computational Expressivity Experiments}



Because of the fundamental difference in underlying compuation mode of LacyNet and LIF, there are certain ML tasks that are trivial for LacyNet to solve but difficult mechanistically for LIF to solve to ideal accuracy. We present experiments of 4 such tasks to illustrate our advantage.
\paragraph{Class Look Up} the input is a single channel that emits exactly one spike at a time $s \in \{0,\dots,7\}$, and the target class is given by a fixed binary label table $y(s)$ over these
eight spike times. The model has two output neurons, and the predicted class is the neuron that spikes first; a tie counts as an error. Task difficulty is controlled by the number of label switches
$r$ in the table (the number of times $y(s)$ changes as $s$ increases), from a single threshold ($r=1$) to parity ($r=7$), so that solving the task requires a non-monotone mapping from input spike
  time to output.

\paragraph{Arbitrary Time Maps} In the arbitrary time map task, a single input channel emits exactly one spike at a time $s \in \{0,\dots,7\}$, and a single output neuron must emit its spike at exactly the target time $D(s)$,
  where $D$ is a random causal map with $s \le D(s) \le 15$. An output counts as correct only if it spikes at exactly the target timestep, so the task requires the layer to remap each input spike
  time to an arbitrary later time rather than to choose between classes. Difficulty is controlled by the number of descents $r$ of the map (the number of times $D(s+1) < D(s)$), from order-preserving
  maps ($r=0$) to maps that reverse direction at every step ($r=7$).

\paragraph{Exact Delay}

In the exact delay task, a single input channel emits exactly one spike at a time $s \in \{0,\dots,7\}$, and a single output neuron must spike at exactly $s + \delta$ for a fixed delay $\delta$, so that every input spike is reproduced $\delta$ steps later. We use $\delta \in \{1, 2, 4, 8\}$, and an output counts as correct only if it occurs at exactly the target timestep.

\paragraph{OR of per-channel lookups}
 two input channels each emit exactly one spike, at times $s_0, s_1 \in \{0,\dots,7\}$, and the target class is $1$ if $s_0 \in A$ or $s_1 \in B$ and $0$
  otherwise, where $A$ and $B$ are fixed sets of spike times given by binary label tables with $r \in \{1, 3, 7\}$ switches. As in the class lookup task, the model has two output neurons, the
  predicted class is the neuron that spikes first, and the clean regime contains all $64$ combinations of $(s_0, s_1)$.

\begin{table}[t]
\centering
\caption{Mechanistic Study Experimental Results}
\label{tab:mech_clean}
\setlength{\tabcolsep}{4pt}
\renewcommand{\arraystretch}{0.92}
\begin{tabular}{@{}lccc@{}}
\toprule
Task & LacyNet & LIF & IF \\
\midrule
Class lookup                 & $100.0 \pm 0.0$ & $83.6 \pm 0.8$ & $81.0 \pm 0.5$ \\
\textit{spread}              & $\mathit{[100.0, 100.0]}$ & $\mathit{[82.8, 84.4]}$ & $\mathit{[80.5, 81.2]}$ \\
Arbitrary time map           & $100.0 \pm 0.0$ & $25.3 \pm 4.7$ & $21.5 \pm 1.6$ \\
\textit{spread}              & $\mathit{[100.0, 100.0]}$ & $\mathit{[20.8, 30.2]}$ & $\mathit{[19.8, 22.9]}$ \\
Exact delay ($\delta \ge 1$) & $94.8 \pm 4.8$  & $25.0 \pm 5.4$ & $13.5 \pm 1.8$ \\
\textit{spread}              & $\mathit{[90.6, 100.0]}$  & $\mathit{[21.9, 31.2]}$ & $\mathit{[12.5, 15.6]}$ \\
OR of per-channel lookups    & $100.0 \pm 0.0$ & $76.6 \pm 5.4$ & $78.8 \pm 3.3$ \\
\textit{spread}              & $\mathit{[100.0, 100.0]}$ & $\mathit{[70.3, 80.2]}$ & $\mathit{[75.0, 81.2]}$ \\
\bottomrule
\end{tabular}
\end{table}

\section{Depth and Scalability Experiments}
To demonstrate practical use of our network architecture we test it on multiple datasets which we encode with TTFS encoding. We present these results in Tab. \ref{tab:datasets}.
\begin{table}[htbp]
\caption{Accuracy Comparison Across Datasets}
\centering
\begin{tabular}{|l|l|l|l|}
\hline
\textbf{Model} & \textbf{Iris} & \makecell[l]{\textbf{Breast Cancer}\\\textbf{Wisconsin}} & \makecell[l]{\textbf{Spiking}\\\textbf{Heidelberg Digits}} \\
\hline
LacyNet & \textbf{96.67\%} & \textbf{93.91\%} & \textbf{67.31\%} \\
\hline
Dense LIF baseline & 93.33\% & \textbf{93.91\%} & 56.01\% \\
\hline
\end{tabular}
\label{tab:datasets}
\end{table}
%
%

\section{Hardware Power Consumption}
To demonstrate the hardware benefit of our network, we use two digital computation paradigms, asynchronous (clockless) and synchronous (with clock signal) to compare LacyNet against a baseline LIF neural network. We perform APR of all 4 cases using Skywater 130nm open source PDK and use switching activity and post-layout GDS to estimate power consumption. For one-spike inputs, every DLGN-based LacyNet layer can be exactly represented by an arrival-time LUT, and we use an adder to perform the hidden state summation. It should be noted that LacyNet implementation doesn't use FP32 arithmetic because our algorithm has been designed specifically to not use any real number arithmetic.
%
%
%
%
%
%
%
%
%
%
%
\begin{table}[htbp]
\caption{Power and Switching Activity Comparison}
\centering
\begin{tabular}{|l|l|l|l|}
\hline
\textbf{Synchronous} &
\makecell[l]{\textbf{Switching}\\\textbf{Activity$^{\mathrm{a}}$}} &
\makecell[l]{\textbf{Total Energy}\\\textbf{per Inference$^{\mathrm{b}}$}} &
\makecell[l]{\textbf{Single Layer}\\\textbf{MNIST Accuracy}} \\
\hline
LIF FP32 & 514.3 & 124.5 & 88.48\% \\
\hline
LacyNet & 403.3 & 118.5 & 91.07\%\\
\hline\hline
\textbf{Asynchronous} &
\makecell[l]{\textbf{Switching}\\\textbf{Activity$^{\mathrm{a}}$}} &
\makecell[l]{\textbf{Total Energy}\\\textbf{per Inference$^{\mathrm{b}}$}} &
\makecell[l]{\textbf{Single Layer}\\\textbf{MNIST Accuracy}} \\
\hline
LIF FP32 $^{\mathrm{c}}$ & 34.27 & 13.0 & 88.48\%\\
\hline
LacyNet $^{\mathrm{c}}$ & 27.11 & 9.6 & 91.07\%\\
\hline
\multicolumn{4}{l}{\footnotesize $^{\mathrm{a}}$million transitions/inference $^{\mathrm{b}}$$\mu J$ $^{\mathrm{c}}$ post-synthesis simulation only}
\end{tabular}
\label{tab1}
\end{table}

\begin{figure}[t]
\centering
\includegraphics[width=0.5\textwidth]{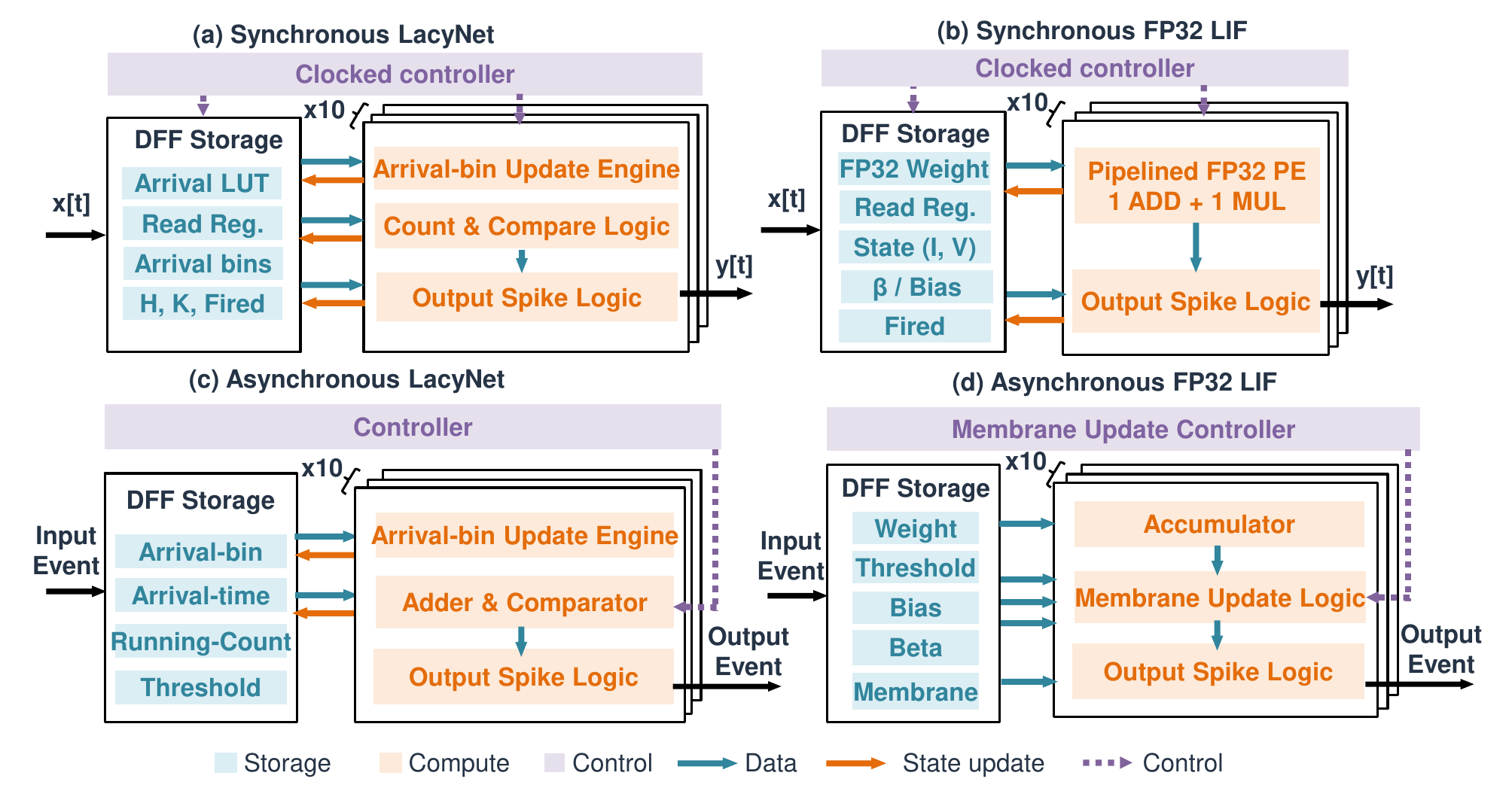}
\caption{High-level hardware architectures}
\label{fig:arch}
\end{figure}

\bibliographystyle{IEEEtran}
\bibliography{references} 

\end{document}